\documentclass[letterpaper, 10 pt, conference]{ieeeconf}
\IEEEoverridecommandlockouts
\usepackage{cite}
\usepackage{amsmath,amssymb}
\usepackage{graphicx}
\graphicspath{{figures/}}
\usepackage{booktabs}
\usepackage{array}
\usepackage{multirow}
\usepackage{url}
\usepackage{xcolor}

\usepackage[protrusion=false,stretch=10,shrink=28,step=1]{microtype}
\newcommand{\ours}{LATCH}

\newcommand{\IEEEPARstart}[2]{#1#2}

\makeatletter
\def\ps@rightpagenum{%
  \def\@oddhead{\hfil\raisebox{0.3in}[0pt][0pt]{\footnotesize\thepage}}%
  \def\@evenhead{\hfil\raisebox{0.3in}[0pt][0pt]{\footnotesize\thepage}}%
  \def\@oddfoot{}\def\@evenfoot{}}
\makeatother

\begin{document}
\addtolength{\topmargin}{9pt}

\title{\LARGE\bfseries \ours{}: Sim-to-Real Visual–Force Learning to Assemble a Terminal into a Connector Housing with Recovery}

\author{Jaehyeok Oh\textsuperscript{*}, Yongmyeong Kwon\textsuperscript{*}, Joonhee Ryoo, and Minho Hwang\textsuperscript{\dag}\thanks{\textsuperscript{*}Equal contribution. \textsuperscript{\dag}Corresponding author.}\thanks{J. Oh, Y. Kwon, and M. Hwang are with the Department of Robotics and Mechatronics Engineering, DGIST, Daegu 42988, Republic of Korea (e-mail: \{ojh7281, yongmyeong.kwon, minho\}@dgist.ac.kr).}\thanks{J. Ryoo is with Korea Cyber University, Seoul, Republic of Korea, and is an external research participant at the Surgical Robotics and Robot Manipulation Laboratory (SurGLab), DGIST.}%
}

\maketitle
\thispagestyle{empty}
\pagestyle{empty}
\makeatletter\def\ps@ieeenotice{\def\@oddhead{\raisebox{10pt}[0pt][0pt]{\parbox[b]{\textwidth}{\centering\footnotesize This work has been submitted to the IEEE for possible publication.\\ Copyright may be transferred without notice, after which this version may no longer be accessible.}}}\let\@evenhead\@oddhead\def\@oddfoot{}\def\@evenfoot{}}\makeatother\thispagestyle{ieeenotice}

\begin{abstract}
Inserting a crimped terminal into a connector housing is challenging because the flexible cable deforms and the housing occludes the terminal. A blocked terminal can bend the cable under further pushing. Real-world recovery demonstrations are costly. We present LATCH, a sim-to-real visual-force imitation learning framework for insertion and recovery. We incorporate measured latching force profiles and sensor characteristics into the simulated force signals. Using privileged simulator states, a scripted teacher demonstrates nominal insertion and recovery from deliberately induced failures. We exclude failure-inducing commands from imitation targets but retain image and force histories to teach recovery. A single policy using camera images and the summed axial force at the gripper jaws is trained only on 3,424 simulated demonstrations. LATCH averaged 95.4\% latching success across three in-distribution difficulty levels in simulation and succeeded in 19 of 20 real-world trials with varying cable bends and terminal roll errors. From predefined failure states, recovery demonstrations raised latching success from 4.4\% to 89.8\% in simulation and from 1/15 to 15/15 on the physical robot.
\end{abstract}

\begin{keywords}
Imitation learning, force and tactile sensing, deformable object manipulation, sim-to-real transfer, assembly.
\end{keywords}

\section{Introduction}
\label{sec:intro}

\IEEEPARstart{W}{ire} harness assembly is a common robotic assembly task involving deformable objects~\cite{yin2021deformable}.
The robot must insert a terminal crimped onto the end of a cable into a cavity in the connector housing and push it until the latch engages~\cite{mirto2025towards}.
Three factors make this task challenging.
First, because the gripper grasps a flexible cable, the terminal pose can vary even when the gripper pose is fixed.
Second, once the terminal enters the cavity, the housing occludes it, and insertion progress is difficult to assess visually~\cite{xing2026contactdp}.
Third, if the terminal is blocked, further gripper motion bends the cable without advancing the terminal.
These factors complicate both first-attempt insertion and recovery after a failed attempt.

\graphicspath{{figures/}}

\begin{figure}[t]
  \centering
  \includegraphics[width=\columnwidth]{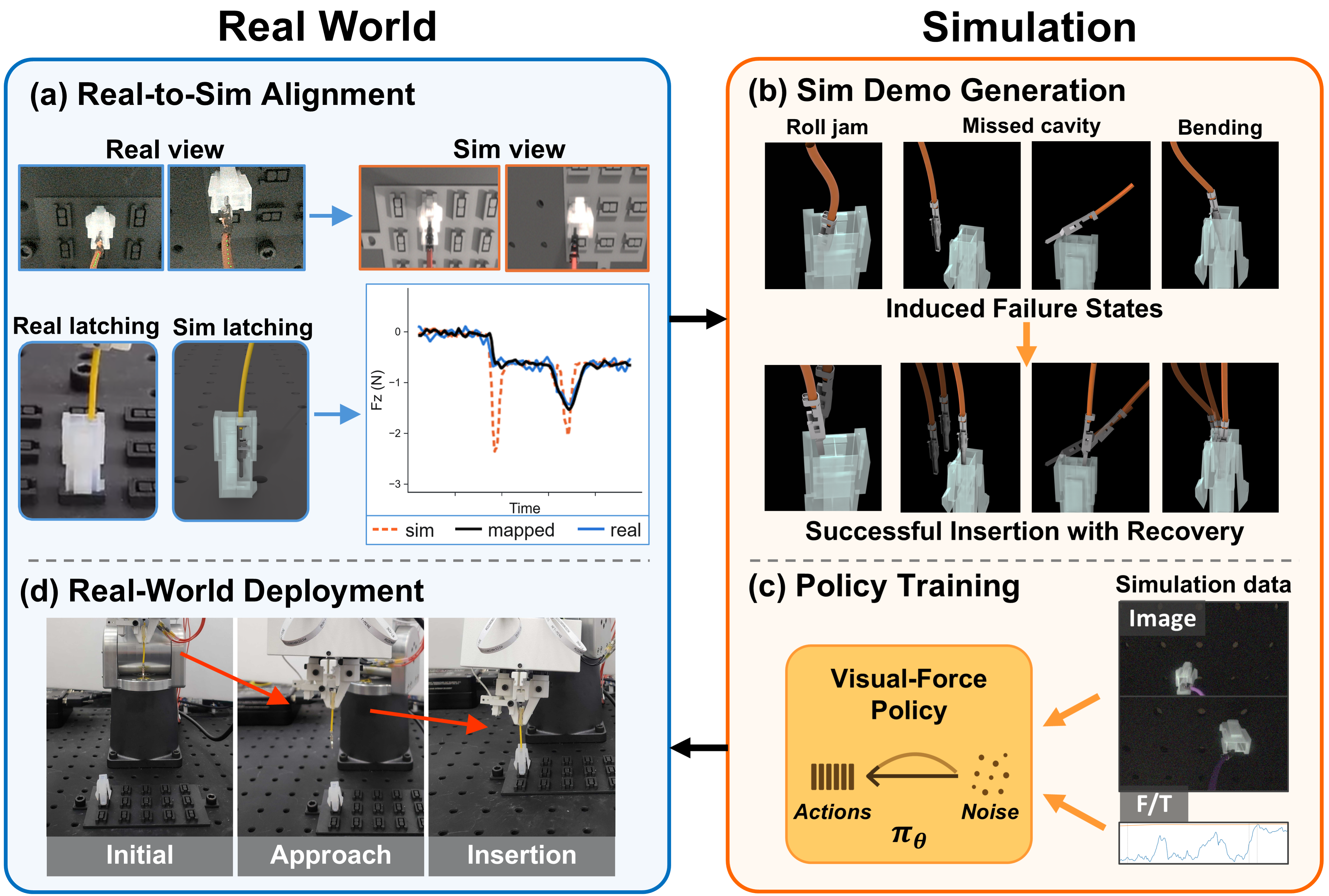}
  \caption{Framework overview. (a) Simulated camera views and F/T signals are aligned
to real measurements. (b) Scripted demonstrations with induced failures and recovery
are generated in simulation. (c) A visual--force policy is trained on them. (d) The
policy is deployed on the real robot without real-world action demonstrations.}
  \label{fig:overview}
\end{figure}

Mirto et al.~\cite{mirto2025towards} estimated the axial orientation of the terminal from images and the pose of the grasped cable from fingertip tactile measurements.
They used these estimates to align and insert the terminal, then verified latch engagement with a pull test.
Subsequent work used stereo vision to estimate the full 6D pose of the terminal~\cite{caporali2026tmech}.
A dual-arm system then used the second arm to hold the connector and refined the connector pose estimate with vision and force-controlled contact scanning~\cite{mirto2026}.
These systems achieved high assembly success rates by combining precise pose estimation with tactile monitoring during insertion~\cite{caporali2026tmech,mirto2026}.
Even after precise initial alignment, however, contact during insertion can bend the cable and alter the terminal pose~\cite{caporali2026tmech}.
The appropriate corrective or recovery motion depends on how the cable bends and where the occluded terminal makes contact.
Images and force measurements reflect both only indirectly, so rules that map these observations to corrective actions are difficult to handcraft.

We therefore adopt visual--force imitation learning, in which the policy learns this mapping from corrective and recovery motions demonstrated by a teacher.
Handling diverse cable deformations and insertion failures requires demonstrations of both nominal insertions and recoveries from failure states~\cite{luo2024cablerouting}.
On a physical robot, collecting such demonstrations is costly: each failure state must be reproduced, the setup must be reset repeatedly, and an operator must intervene and verify latch engagement~\cite{luo2024cablerouting,liu2024forcemimic}.
We instead generate the cable configurations and contact states in simulation and reduce the discrepancies between simulated and real observations (Fig.~\ref{fig:overview}).

Once the housing occludes the terminal, forces transmitted through the cable provide cues about insertion progress~\cite{xing2026contactdp,caporali2026tmech}.
The latching force depends on cable deformation, local elastic deformation of the latch, and friction, and is difficult to reproduce accurately in simulation.
We use a physics engine to simulate cable deformation and contact, and blend measured force profiles into the simulated axial force during latching.
We also incorporate measured sensor noise, filter characteristics, and camera parameters into the simulator and vary the rendering conditions across demonstrations.

A scripted teacher uses the simulated terminal pose, insertion depth, and cable deformation, which are difficult to observe on the physical robot, to generate nominal insertion and recovery demonstrations.
When the teacher commands erroneous motions to induce a failure, we exclude these actions from the training targets but retain the corresponding observations in the policy's input history.
Unlike the teacher, the deployed policy observes only camera images and the summed axial force from the force/torque (F/T) sensors on both gripper jaws; it predicts gripper velocities, and a separate done head stops the gripper once the terminal has latched.

This work makes two contributions.
\begin{itemize}
  \item \textbf{Measurement-informed simulation for visual--force policy learning.}
  We present LATCH, a sim-to-real visual--force imitation learning framework for cable-terminal insertion and recovery.
  A physics engine simulates cable deformation and contact, and we incorporate measured latching force profiles and sensor characteristics into the simulated force signals.
  The simulation provides the visual--force observations on which the policy is trained, without real-world action demonstrations.

  \item \textbf{Recovery-oriented demonstration generation and sim-to-real transfer.}
  A scripted teacher generates recovery demonstrations by deliberately inducing three types of insertion failure (missed cavities, roll-induced jams, and excessive cable bending) and by starting episodes from failure states.
  We exclude the erroneous commands from imitation targets but keep the associated observation histories, so that a single policy learns both nominal insertion and recovery.
  In simulation, recovery demonstrations raised latching success from predefined failure states from 4.4\% to 89.8\%.
  On the physical robot, LATCH latched in 19 of 20 insertion trials and in all 15 failure-state trials, compared with 1 of 15 for the policy trained without recovery demonstrations.
\end{itemize}

\section{Related Work}
\label{sec:related}

\subsection{DLO Manipulation and Cable Insertion}
\label{sec:rw-insertion}

Learning to manipulate deformable linear objects (DLOs) can require many recovery demonstrations.
For cable routing, Luo et al.~\cite{luo2024cablerouting} collected 1,442 demonstrations on a physical robot for the clip insertion primitive alone, including approximately 600 recovery demonstrations.
Insertion of cable-attached components has been studied for USB Type-C connectors~\cite{wu2025typec}, connector mating~\cite{kienle2025}, and wire harness terminals~\cite{mahmoud2026}.
For wire terminals, prior systems estimated the terminal and connector poses before insertion, monitored insertion through tactile feedback, and verified latch engagement with a pull test~\cite{mirto2025towards,caporali2026tmech,mirto2026}.
ContactDP instead learns corrective motions for connector insertion from wrist RGB, tactile, and F/T signals~\cite{xing2026contactdp}.
We learn both corrective and recovery motions for insertion through a flexible cable, where the transmitted force can itself alter the terminal pose.

\subsection{Simulated Demonstrations for Failure Recovery}
\label{sec:rw-sim}

Perturbing the demonstrator's actions during data collection yields demonstrations of the resulting corrections~\cite{laskey2017dart}.
SimWeaver trained RGB policies exclusively on demonstrations generated in a simulator calibrated against measurements, and transferred them to real-world cloth and bag manipulation~\cite{hu2026simweaver}.
We combine command perturbation with failure-state initialization in simulation, where a scripted teacher with access to the terminal pose and cable deformation demonstrates the recovery.

\subsection{Visual--Force Policy Learning and Sim-to-Real Transfer}
\label{sec:rw-vf}

Imitation learning for contact-rich manipulation often combines visual and force feedback~\cite{xie2025survey}.
ManipForce integrates images and F/T measurements acquired at different rates into a single diffusion policy~\cite{lee2025manipforce}, while RDP and ImplicitRDP combine slow visual planning with fast responses to contact~\cite{han2025rdp,chen2025implicitrdp}.
For sim-to-real transfer, visual discrepancies have been addressed through domain randomization~\cite{tobin2017domain} and photometric augmentation~\cite{hu2026simweaver}.
Force discrepancies have been addressed through dynamics randomization~\cite{noseworthy2025forge}, decoupling force direction from magnitude~\cite{yang2026direction}, and representations that suppress sensor bias~\cite{wang2026pace}.
Other work co-trains on simulated data and a small set of real-world demonstrations~\cite{maddukuri2025cotraining}.
We instead incorporate measured latching force profiles, sensor noise, and filtering directly into the simulated axial force, and train the policy without real-world action demonstrations.

\section{Method}
\label{sec:method}

\subsection{Task and Policy Overview}
At the start of each real-world trial, the robot grasps the cable 20~mm behind the crimp, measured along the cable. The goal is to insert the terminal into the target cavity of the connector housing until its locking wing engages the retaining ledge. A bend in the cable between the gripper and the terminal can move the tip away from the cavity opening. Even after the tip enters the cavity, the terminal can catch on the internal features if its roll is misaligned.

\begin{figure*}[!t]
\centering
\includegraphics[width=\textwidth]{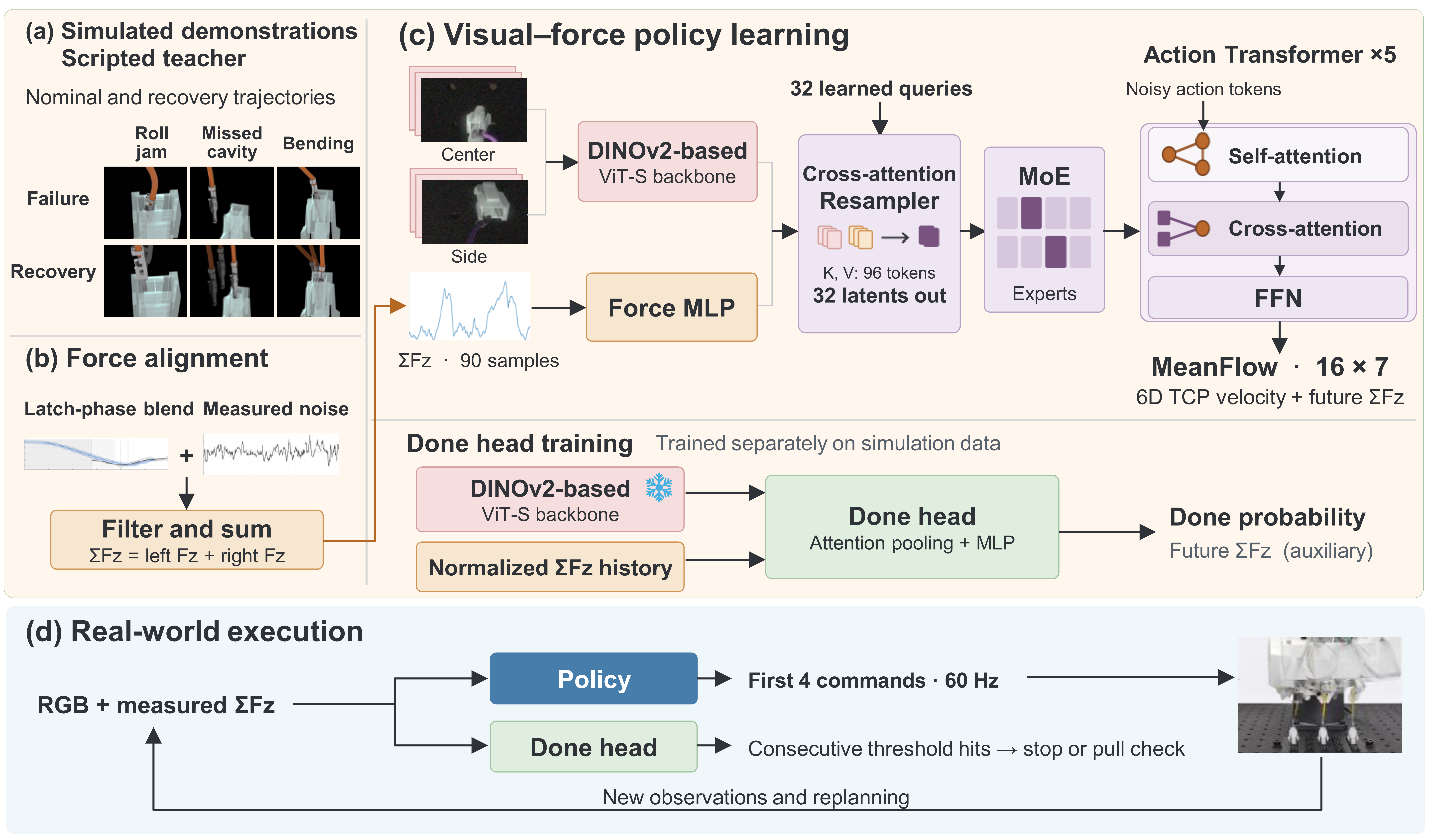}
\caption{LATCH framework. (a) A scripted teacher uses privileged simulator states to demonstrate nominal insertion and recovery from three types of failure. (b) We blend measured latching force profiles into the simulated jaw forces, add recorded noise, and filter and sum the signals. (c) The visual--force policy predicts a sequence of gripper velocities. A separately trained head estimates the probability of completion. (d) The robot executes the first part of each sequence and replans from new observations until the done head signals that the terminal has latched.}
\label{fig:latch-framework}
\end{figure*}

As shown in Fig.~\ref{fig:latch-framework}, the policy predicts gripper translational and angular velocities from front- and side-camera images and the summed axial force $F_z$ measured at the two gripper jaws.

\subsection{Simulation Setup for Terminal Insertion}
\label{sec:ft-alignment}
\subsubsection{Cable Deformation and Terminal Latching}
In Newton~\cite{newton}, the grasped cable segment follows the commanded gripper pose. We use Newton's rod model to capture bending of the free cable between the gripper and the crimp, including when the terminal catches inside the housing. The terminal is rigidly attached at the crimp. Dahl friction~\cite{dahl1976friction} models the residual bend after the cable is unloaded.

In the real connector, the locking wing deflects as it passes the retaining ledge and springs back to secure the terminal. In simulation, a ramp on the terminal pushes two spring-loaded sliders apart. The sliders close after the ramp passes (Fig.~\ref{fig:locking-mechanism}(a)--(c)). They can also close if the terminal backs out. We therefore count a latch only if the tip depth at closure is at least as great as the maximum depth recorded while the sliders were open.

\subsubsection{Gripper Force Sensor Modeling}
We compute a single six-axis wrench at the grasp point from the external and inertial loads on the free cable and terminal. To obtain the loads at the two jaw-mounted F/T sensors, we distribute this wrench between the jaws using a grasp model that accounts for the location and stiffness of each contact~\cite{cutkosky1989compliance,murray1994mathematical}.

\begin{figure}[!t]
\centering
\includegraphics[width=.84\columnwidth]{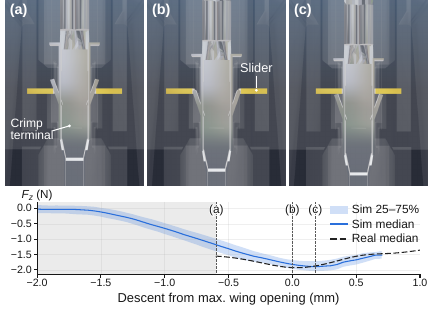}
\caption{Locking mechanism and axial force during insertion. The sliders move apart as the terminal advances from (a) to (b) and return to retain it at (c). The dotted lines mark the corresponding positions on the force plot. The curves show the simulated and measured median $F_z$ profiles. The simulated profile incorporates measured force during final latching.}
\label{fig:locking-mechanism}
\end{figure}

As shown in Fig.~\ref{fig:latch-framework}(b), we incorporate measured latching forces and sensor noise into the simulated jaw signals. For each jaw, we align the axial-force profiles from six real insertions at peak compression near latching. We then take the median force at each gripper displacement and smooth the resulting curve. During final insertion, we blend each reference profile into the corresponding simulated axial force. We then add a continuous segment of sensor noise recorded at 100~Hz to each jaw signal, apply the filter used on the robot, and sum the two filtered axial forces to obtain $F_z$. The lower panel of Fig.~\ref{fig:locking-mechanism} compares the resulting simulated median $F_z$ with the measured median.

\subsubsection{Domain Randomization}
For each demonstration, we sampled the free cable length from the gripper jaw face to the crimp uniformly between 10 and 30~mm. We varied the initial bend in any direction up to $40^\circ$ ($15^\circ$ for free lengths of 15~mm or less). The terminal axis could deviate from the cable direction at the crimp by up to $5^\circ$. We varied the housing position by $\pm40$~mm along each horizontal axis. For demonstrations starting with the approach, we sampled the initial terminal roll uniformly from $[-25^\circ,25^\circ]$. We sampled the cable's bending modulus, residual curvature, damping time, and friction coefficient uniformly within $\pm20\%$ of their respective nominal values. We set the front and side camera intrinsics and mounting poses from measurements on the real robot. When collecting the 17 types of insertion and recovery demonstrations, we also varied camera viewpoint and exposure, lighting, cable color, and the placement of distractors around the housing.

\subsection{Demonstration Generation for Insertion and Recovery}
\label{sec:demonstrations}
A scripted teacher generated the insertion and recovery demonstrations in simulation (Fig.~\ref{fig:latch-framework}(a)). It used the target cavity position and the terminal's 3-D pose to bring the tip to the opening and align the insertion axis and roll. During insertion, it monitored tip depth and axial force and used the cable centerline to determine the direction and magnitude of bending. For full insertion demonstrations, recording began at the approach to the target cavity. After the teacher confirmed latching from the slider displacement and tip depth (Section~\ref{sec:ft-alignment}), recording continued through the additional press and the subsequent hold.

\subsubsection{Physically Induced Failures}
The recovery demonstrations covered three cases: the terminal missed or slipped out of the target cavity, its orientation prevented insertion, or the cable bent excessively during insertion. We induced these failures by commanding motions such as lowering the terminal beside the housing or continuing to press a blocked terminal. The images and forces at the onset of recovery thus reflected the contact and cable deformation that led to the failure. To sample rare contact states more often, we also began some demonstrations at the cavity entrance or with the terminal partially inserted.

\subsubsection{Deformation-Based Recovery}
If the tip missed the cavity or slipped out, including during straightening, the teacher lifted the terminal, located the tip again, and repeated the approach. If the terminal lay on its side against the housing, the teacher lifted it and realigned its long axis with the insertion direction. If the cable and terminal left both camera views, the teacher raised the gripper until they reappeared.
During pressing, the teacher monitored the maximum lateral deviation of the cable centerline from the line joining its ends. An increase of at least 1~mm from the start of the press indicated a possible jam. The teacher then selected a recovery motion based on the insertion depth of the terminal tip. Near the cavity entrance, it shifted the terminal laterally to clear the rim.
Farther inside, it retracted to relieve the contact load, corrected the roll about the terminal tip, and reinserted the terminal.
When the locking wing was near the retaining ledge, the same increase in cable deflection prompted the teacher to straighten the cable while the terminal remained in the cavity. If a residual bend persisted, the teacher moved the gripper in an arc about the crimp to bend the cable past straight in the opposite direction, then realigned the gripper and resumed insertion.

\subsubsection{Excluding Induced Errors from Imitation}
We excluded a training sample if any of its 16 target commands belonged to a motion deliberately used to induce a failure. We retained the corresponding images and force measurements in the observation history for the subsequent recovery actions.

\subsection{Imitation Policy and Real-World Execution}
\label{sec:imitation-policy}
We train a single action policy on the insertion and recovery demonstrations described in Section~\ref{sec:demonstrations}. Fig.~\ref{fig:latch-framework}(c) shows the architecture of the action policy and the separately trained done head.

\subsubsection{Observation Encoding}
The front and side cameras share a DINOv2-based ViT-S backbone~\cite{oquab2024dinov2} with a convolutional feature projector. We initialize both from the public RF-DETR Seg Nano checkpoint~\cite{rfdetr} trained on COCO instance segmentation~\cite{lin2014coco} and train them jointly with the action policy. For each view, we encode the current frame and the frames from 0.5 and 1~s earlier. We add 2-D positional embeddings to the projected features and pool them with a learned query to obtain one image token per frame.
The policy receives 90 samples of $F_z$ over the preceding 1.5~s. On the real robot, we select the most recent filtered measurement at or before each sampling instant on a 60~Hz time grid. We linearly map $[-2,10]$~N to $[-1,1]$ and clip values outside this range. An MLP projects each $F_z$ sample to the same dimension as an image token. We add modality and time embeddings to the image and force tokens, then use cross-attention to obtain 32 observation tokens.

\subsubsection{Action Generation and Normalization}
Following MoE-DP~\cite{cheng2025moedp}, we use a mixture of experts (MoE) whose router selects two of eight experts for each observation window. A Transformer attends to $Z'_t$, the weighted sum of their output tokens, to estimate the average velocity field of the One-step MeanFlow Policy (OMP)~\cite{fang2026omp}. In one inference step, OMP predicts a sequence of 16 gripper velocity commands at 60 Hz. In both simulation and real-world execution, the controller executes the first four commands before replanning from new observations. Each command comprises three translational and three angular velocity components. The policy also predicts $F_z$ immediately after each command.
To represent both fast approach motions and small corrections during insertion, we apply an $\operatorname{asinh}$ transform to each velocity component. Let $a_{i,k}$ denote component $k$ of training sample $i$ and $\sigma_k$ its standard deviation. The normalized velocity is
\begin{equation}
\label{eq:action-normalization}
\begin{aligned}
s_k&=\max_i\bigl|\operatorname{asinh}(a_{i,k}/\sigma_k)\bigr|,\\
\tilde a_{i,k}&=\operatorname{asinh}(a_{i,k}/\sigma_k)/s_k .
\end{aligned}
\end{equation}

For vertical velocity, we exclude the fast approach phase when estimating $\sigma_z$ to preserve small velocity differences during insertion. We include it when computing $s_z$ to cover the full velocity range. At inference, we clip the predictions to $[-1,1]$ and invert~\eqref{eq:action-normalization} to recover translational velocities in mm/s and angular velocities in deg/s.

\subsubsection{Policy Training}
We minimize the policy loss
\begin{equation}
\label{eq:policy-loss}
\begin{aligned}
\mathcal{L}_{\mathrm{policy}} ={}& \mathcal{L}_{\mathrm{OMP}} + 0.2\mathcal{L}_{F_z} + \mathcal{L}_{\mathrm{pose}} + \mathcal{L}_{\mathrm{done}} \\
&+ 0.1\mathcal{L}_{\mathrm{bal}} + 0.01\mathcal{L}_{\mathrm{ent}} .
\end{aligned}
\end{equation}
$\mathcal{L}_{\mathrm{OMP}}$ is the OMP loss~\cite{fang2026omp} on six velocity components. $\mathcal{L}_{F_z}$ is the mean squared error on the force channel's MeanFlow target. We give both losses greater weight in underrepresented ranges of peak force and velocity change. The router uses the load-balancing and entropy losses $\mathcal{L}_{\mathrm{bal}}$ and $\mathcal{L}_{\mathrm{ent}}$ from MoE-DP~\cite{cheng2025moedp}.
To discourage reliance on cable shape alone when locating the terminal, we train linear heads on front- and side-view image tokens before visual--force fusion. Using simulator labels, we define the \emph{auxiliary pose losses} as
\begin{equation}
\label{eq:pin-pose-loss}
\begin{aligned}
\mathcal{L}_{\mathrm{pose}} ={}& \mathcal{L}_{\mathrm{tilt}} + \mathcal{L}_{\mathrm{offset}} + \mathcal{L}_{\mathrm{depth}} \\
&+ \mathcal{L}_{\mathrm{roll}} + 0.1\mathcal{L}_{\mathrm{vis}}.
\end{aligned}
\end{equation}
In the gripper frame, $\mathcal{L}_{\mathrm{tilt}}$ and $\mathcal{L}_{\mathrm{offset}}$ supervise the horizontal components of the terminal's unit axis and the displacement from the target cavity center to the tip, respectively. $\mathcal{L}_{\mathrm{depth}}$ supervises tip depth below the housing top. We clip these three targets in magnitude at $\sin 40^\circ$, 10~mm, and 20~mm, respectively, then divide each by its limit. $\mathcal{L}_{\mathrm{roll}}$ uses $(\sin\theta,\cos\theta)$ for roll angle $\theta$. Each regression term averages squared Euclidean error over valid samples. $\mathcal{L}_{\mathrm{vis}}$ averages binary cross-entropy for tip observability over labeled views and frames.
Using simulated segmentation masks and terminal geometry, we supervise tilt when the body is visible and offset when the tip is observable. Depth requires both conditions. A tip hidden inside a cavity counts as observable if the body remains visible. We supervise roll in every labeled view.

To encode completion cues, we train an auxiliary linear classifier on the mean of the MoE output tokens. Its binary cross-entropy $\mathcal{L}_{\mathrm{done}}$ weights positives by 10, negatives in the 3~s before completion by 5, and all other samples by 1.

\subsubsection{Completion Detection and Real-World Execution}
After training the action policy, we freeze its weights and train a separate done head on the same simulated demonstrations. The head combines features from the policy's image encoder at the three observation times in both views with the preceding 1.5~s of $F_z$. Positive labels begin once the gripper has completed the post-latch press and settled. Intervals in which the teacher induces a failure serve as negative examples. We use weighted binary cross-entropy for completion detection and an auxiliary smooth $L_1$ loss for future $F_z$ prediction.

On the real robot (Fig.~\ref{fig:latch-framework}(d)), the controller executes the first four commands of each sequence and replans from new observations. It stops the gripper when the separate done head's probability reaches the threshold for a preset number of consecutive predictions. In the \textit{w/o F/T} variant, both the action policy and the done head receive only images, and the done head outputs only a probability.
\section{Experiments}
\label{sec:experiments}

\begin{figure}[!t]
\centering
\includegraphics[width=\columnwidth]{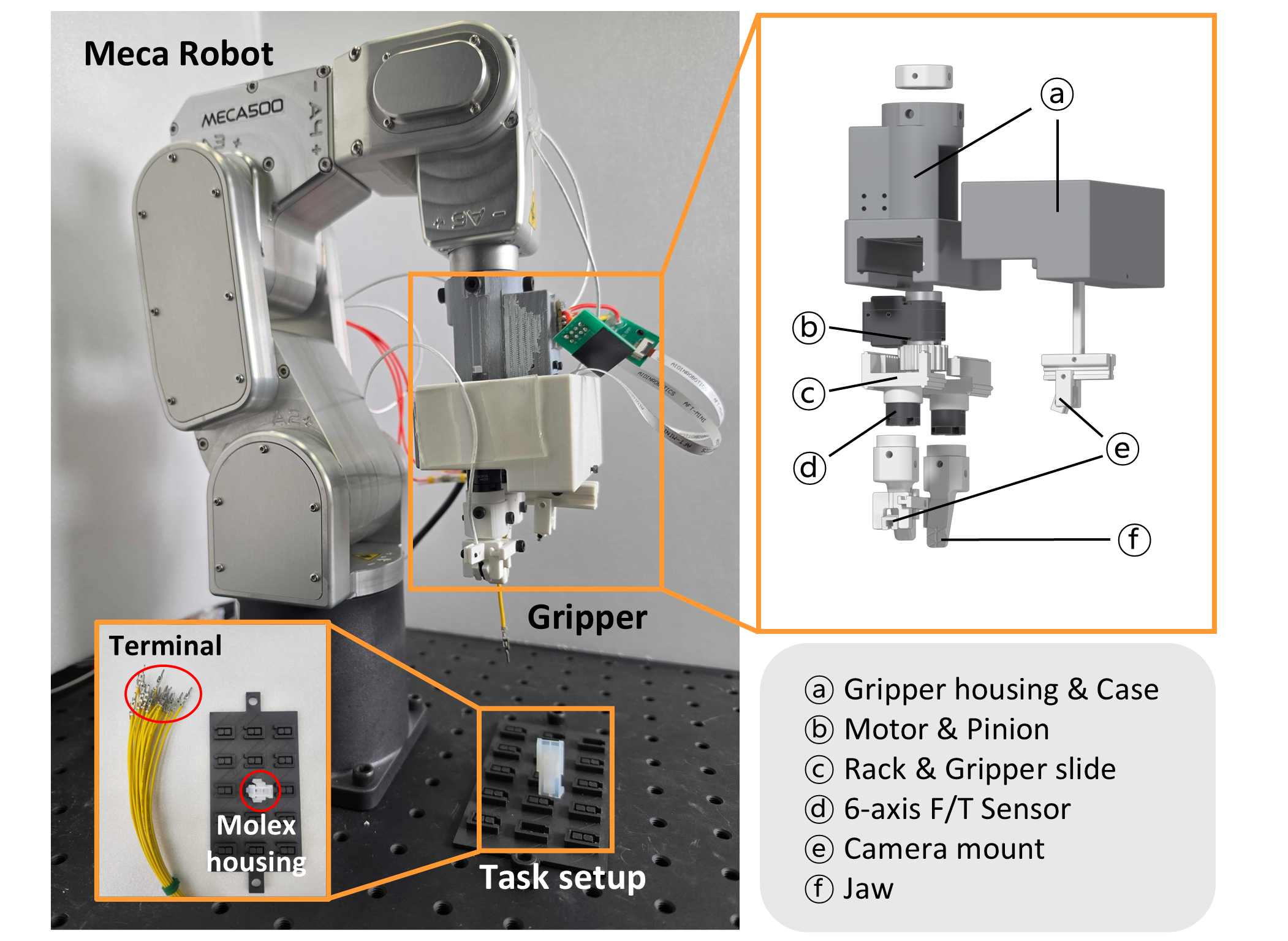}
\caption{Real-World setup. A custom gripper is mounted on a Meca500 arm. Right: exploded view of the gripper, in which a 6-axis F/T sensor is installed between each jaw and its slide. Bottom left: crimped terminals and the Molex housing mounted on the fixture plate.}
\label{fig:hardware}
\end{figure}

\subsection{Experimental Setup}
\label{sec:task-data-baselines}
\subsubsection{Simulation and Robot Setup}
The robot initially holds a crimped Molex~5558 terminal by its cable. It inserts the terminal into the target cavity of a two-cavity 5559-02P housing until the latch engages. We ran Newton's VBD solver~\cite{chen2024vbd} at 1,200~Hz, pausing the simulation during policy inference. We used measured parameters for both cameras and kept the lighting and background fixed during evaluation.

On the physical robot (Fig.~\ref{fig:hardware}), a gripper mounted on a Meca500 grasped the cable 20~mm behind the crimp, measured along the cable. An AFT50 sensor on each jaw measured force at 100~Hz. The front and side cameras acquired images at 30~Hz. We ran policy inference on a PC with an AMD Ryzen~9 9950X CPU and an NVIDIA GeForce RTX~5080 GPU.

\subsubsection{Training Data and Policy Variants}
LATCH, ACT, and the three ablations used the same split of 3,606 simulated insertion and recovery demonstrations, with 3,424 for training and 182 for validation. We initialized all image encoders with the same pretrained weights. For each policy, we used the same checkpoint in simulation and on the physical robot.

For the ACT baseline~\cite{zhao2023act}, we replaced only LATCH's OMP (7.42M trainable parameters) with ACT's conditional VAE action generator (7.47M).

In \textit{w/o F/T}, the action policy neither receives nor predicts $F_z$. The \textit{w/o MoE} variant passes the observation tokens directly to OMP. For \textit{w/o pose losses}, we omit the entire $\mathcal{L}_{\mathrm{pose}}$ term defined in~\eqref{eq:pin-pose-loss} from the policy loss in~\eqref{eq:policy-loss}.

\subsection{Experimental Design}
\label{sec:evaluation-protocol}
\subsubsection{Insertion and Latching}
We compared latching success rates across policies under different initial conditions. On the physical robot, we also tested how visual distractors and cable bending stiffness affected LATCH.

In simulation, we evaluated all policies in Table~\ref{tab:sim-success}, including those trained with different proportions of recovery demonstrations. The gripper started 137~mm above the housing top. We varied the housing position by $\pm40$~mm along each horizontal axis.

We defined four difficulty levels by jointly increasing the free cable length, initial bend angle, and initial terminal roll error (Table~\ref{tab:initial-sim}). Extreme included roll errors beyond the $\pm25^\circ$ range used in training demonstrations that began with the approach. At each level, we evaluated all policies on the same 300 seeds held out from training. We report mean success rates over 3--4 runs per level with the same seeds. We used slider displacement in the target cavity and tip depth to determine whether the latch engaged within 50~s. We did not use the done head in simulation.

\begin{table}[!tb]
\caption{Simulated initial conditions. Free length spans grasp to crimp. Roll error is measured about the insertion axis (world \(z\)) from the cavity-aligned orientation.}
\label{tab:initial-sim}
\centering\footnotesize
\setlength{\tabcolsep}{3.5pt}
\begin{tabular*}{\columnwidth}{@{\extracolsep{\fill}}lrrr@{}}
\toprule[1.2pt]
\textbf{Difficulty} & \textbf{Free length (mm)} & \textbf{Bend ($^\circ$)} & \textbf{$|$Roll error$|$ ($^\circ$)} \\
\midrule[0.45pt]
Easy    & 16.0--18.7 & 0--10  & 0--5 \\
Medium  & 18.7--21.3 & 10--25 & 5--15 \\
Hard    & 21.3--24.0 & 25--35 & 15--25 \\
Extreme & 24.0--27.0 & 35--40 & 25--35 \\
\bottomrule[1.2pt]
\end{tabular*}
\end{table}

\begin{figure}[t]
  \centering
  \includegraphics[width=\columnwidth]{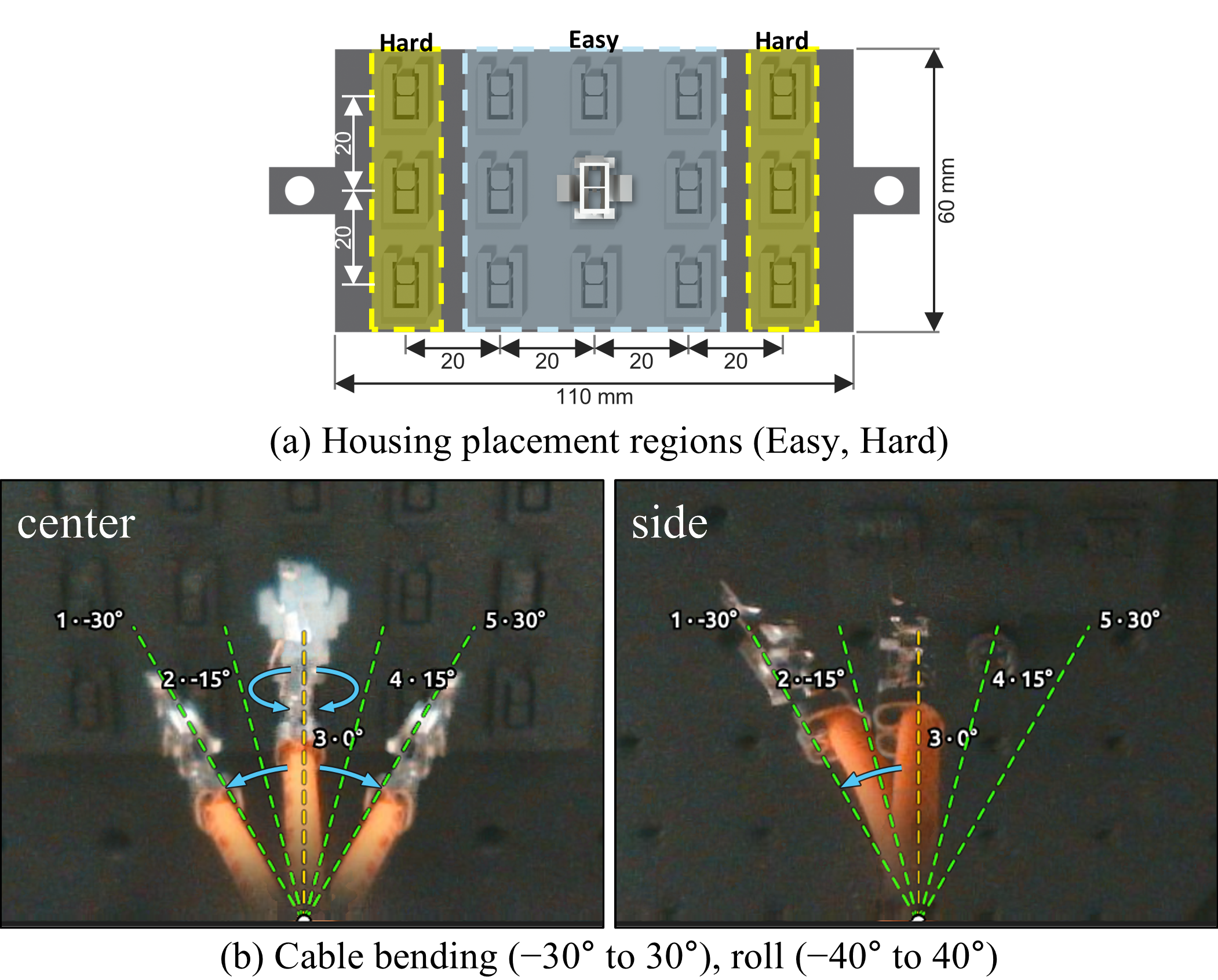}
  \caption{Evaluation conditions.} 
  \label{fig:conditions}
\end{figure}

On the physical robot, we tested approach and latching separately for LATCH, ACT, and the three ablations. We omitted \textit{w/o F/T} from the approach test because we expected axial force to have little effect before contact. Each trial began with the gripper holding the cable and pointing straight down, its tool center point (TCP) 130~mm above the floor. We used AWG~22 cable unless otherwise specified. We varied the initial cable bend and terminal roll error across four conditions (Fig.~\ref{fig:conditions}(b)). In C1, the cable was straight and the roll error was zero. In C2, we varied only the cable bend. We set the bend angle to $-30^\circ$, $-15^\circ$, $+15^\circ$, or $+30^\circ$ in the Center (front-camera) view or to $-30^\circ$ in the Side view. The angle in the other view was $0^\circ$. In C3, we varied only the roll error ($+30^\circ$, $+35^\circ$, $+40^\circ$, $-35^\circ$, or $-40^\circ$). C4 combined cable bend and roll error.

In the approach test, we used C1 at 15 housing positions in the camera's field of view. We classified the nine central positions as Easy and the six peripheral positions as Hard (Fig.~\ref{fig:conditions}(a)). An approach succeeded if the tip entered the target cavity opening.

For the latching test, we fixed the housing and ran five trials per policy in each of C1--C4. Table~\ref{tab:real-success} reports the actual latching success rate and the done head's latch detection rate separately.

Keeping the cable configuration and housing position as in C1, we tested LATCH in 10 trials across three arrangements of visual distractors around the housing (Fig.~\ref{fig:real-trials}).

To test whether LATCH could straighten cables of different bending stiffnesses and resume insertion, we applied the maximum C2 bend to AWG~20, 22, and 24 cables. We bent each cable in the same direction to an initial angle of approximately $30^\circ$ in the image and ran 10 trials per gauge. Both tests used the same latching criterion as C1--C4.

\subsubsection{Recovery from Insertion Failures}
We varied the amount of recovery data drawn from the 3,236 training episodes that included a failure or a recovery motion. Within each scenario, we retained the recovery and reinsertion segments from 0\%, 5\%, or 100\% of these episodes. Across scenarios, the three settings used recovery data from 0, 163, and all 3,236 episodes (LATCH), respectively. We kept the sample count per epoch constant by adding nominal insertion demonstrations generated with different seeds.

To assess how these proportions affected recovery, we measured latching success from three failure states in simulation and on the physical robot (Fig.~\ref{fig:recovery}).

\textit{R1 (Roll jam).}
The terminal starts 11--14~mm inside the target cavity with a roll error of $20^\circ$--$30^\circ$. The robot must correct the roll and resume insertion.

\textit{R2 (Cavity miss).}
The terminal tip starts beyond one of the four sides of the housing. The robot must lift the terminal above the top of the housing and guide the tip into the target cavity.

\textit{R3 (Excessive bend).}
The terminal starts 10--12~mm inside the target cavity with the cable bent. The robot must straighten the cable until its minimum bend radius is at least 25~mm.

In simulation, we compared policies over 128 distinct initial conditions per failure state. We reproduced each state on the physical robot using the same criteria and ran five trials per policy per state. In both settings, success required latching in the target cavity within 50~s.

\subsubsection{Terminal Alignment}
To assess how the auxiliary pose losses affected action generation, we measured terminal alignment. In simulation, we ran LATCH and \textit{w/o pose losses} from the same 64 initial conditions, with the tip 5~mm above the cavity entrance. We measured alignment errors when the tip reached a depth of 5~mm below the entrance (Fig.~\ref{fig:pose-ablation}(a)). Position error was the horizontal distance from the tip to the cavity center. Orientation error was the angle of rotation from the current terminal orientation to the target orientation, which had a $5^\circ$ tilt in the $+Y$ direction of the housing frame and $0^\circ$ roll. On the physical robot, we compared the two policies' success rates by condition in the C1--C4 latching tests (Fig.~\ref{fig:pose-ablation}(b)).

\subsection{Results}
\label{sec:results}
\label{sec:simulation-results}
\label{sec:real-robot-results}
\label{sec:real-ablation-studies}
\subsubsection{Insertion and Latching}
Tables~\ref{tab:sim-success} and~\ref{tab:real-success} report latching results in simulation and on the physical robot, respectively.

\begin{figure}[!t]
\centering
\includegraphics[width=\columnwidth]{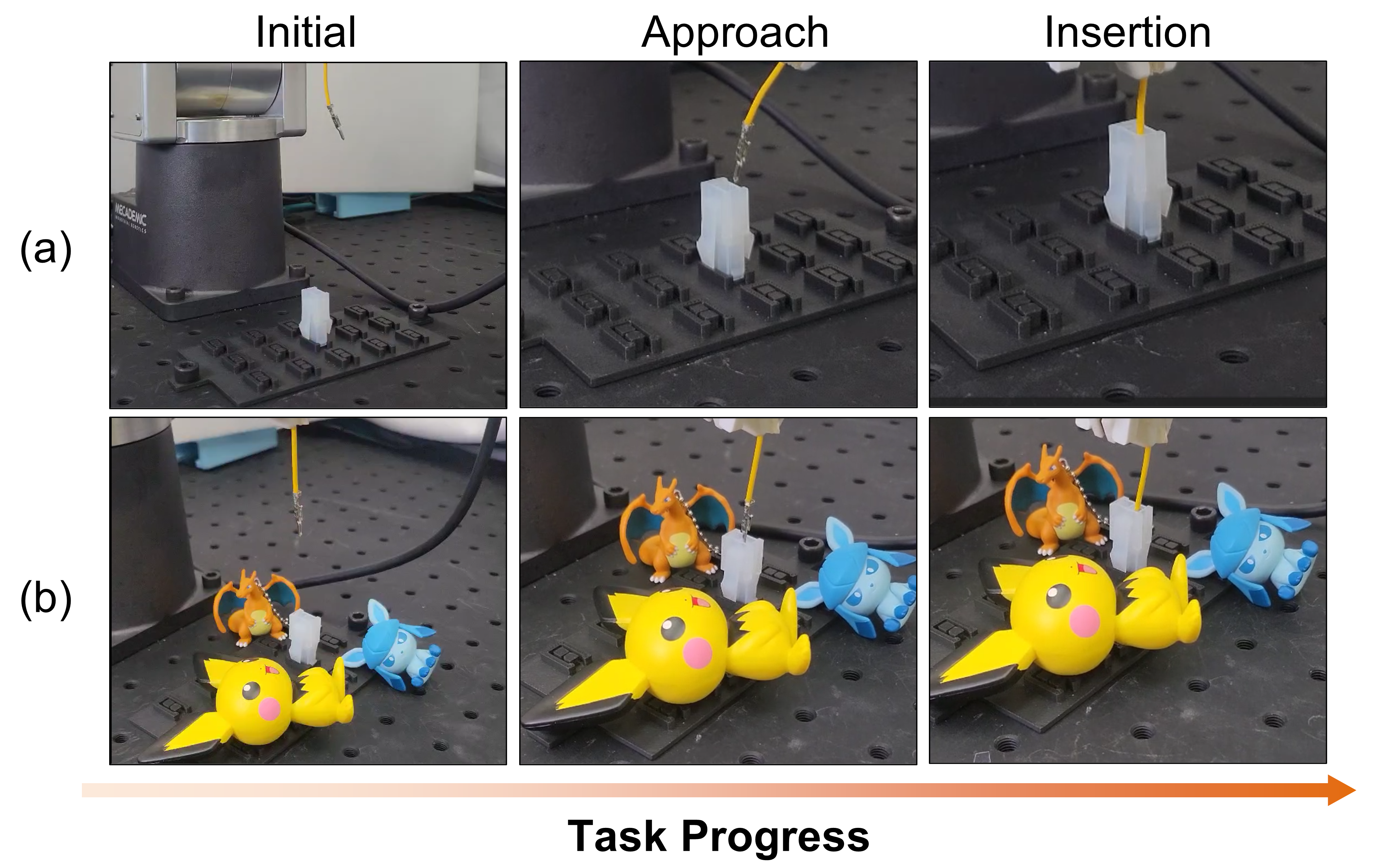}
\caption{Trials of LATCH on the physical robot (a) without and (b) with distractors around the housing. Columns show the initial state, approach, and insertion.}
\label{fig:real-trials}
\end{figure}

\begin{table}[!t]
\caption{Simulated latching success rates (\%)}
\label{tab:sim-success}
\centering\footnotesize
\setlength{\tabcolsep}{3pt}
\setlength{\heavyrulewidth}{0.85pt}
\renewcommand{\arraystretch}{0.95}
\setlength{\aboverulesep}{1.5pt}
\setlength{\belowrulesep}{2pt}

\begin{tabular*}{\columnwidth}{@{\extracolsep{\fill}}lrrrr@{}}
\toprule
\textbf{Method} & \textbf{Easy} & \textbf{Medium} & \textbf{Hard} & \textbf{Extreme} \\
\midrule
\textbf{LATCH} & \textbf{100.0} & \textbf{97.6} & \textbf{88.7} & \textbf{68.0} \\
ACT & 47.0 & 18.7 & 1.3 & 0.0 \\
\midrule[0.35pt]
w/o F/T & 99.7 & 92.7 & 80.7 & 64.3 \\
w/o MoE & 100.0 & 98.7 & 83.0 & 71.3 \\
w/o pose losses & 93.7 & 76.7 & 55.0 & 27.3 \\
\midrule[0.35pt]
0\% recovery & 100.0 & 86.3 & 21.7 & 2.3 \\
5\% recovery & 96.3 & 85.7 & 55.3 & 25.0 \\
\bottomrule
\end{tabular*}

\end{table}

\begin{figure}[!t]
    \centering
    \includegraphics[width=\columnwidth]{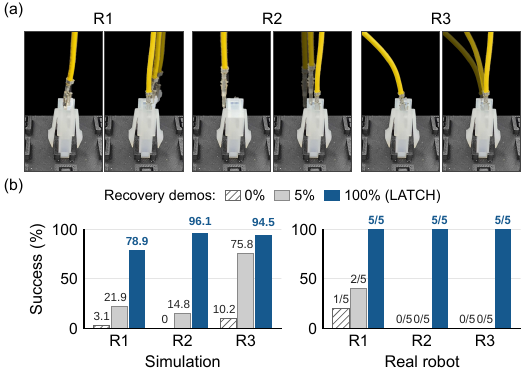}
    \caption{(a) Failure conditions and recovery motions.
    (b) Recovery success rates for varying proportions of recovery demonstrations.}
    \label{fig:recovery}
\end{figure}

\begin{table}[!t]
\caption{Real-world results with 22 AWG cable (successes/trials). Overall: latching over C1–C4. Done: latching confirmed by the done head.}
\label{tab:real-success}
\centering\footnotesize
\setlength{\tabcolsep}{2.5pt}
\renewcommand{\arraystretch}{1.05}
\setlength{\aboverulesep}{1.5pt}
\setlength{\belowrulesep}{2pt}
\setlength{\cmidrulesep}{0pt}
\begin{tabular*}{\columnwidth}{@{\extracolsep{\fill}}lcccccccc@{}}
\toprule[0.85pt]
 & \multicolumn{2}{c}{\textbf{Approach}} & \multicolumn{6}{c}{\textbf{Latching}} \\
\cmidrule(lr){2-3}\cmidrule(l){4-9}
\textbf{Method} & \textbf{Easy} & \textbf{Hard} & \textbf{C1} & \textbf{C2} & \textbf{C3} & \textbf{C4} & \textbf{Overall} & \textbf{Done} \\
\midrule
\textbf{LATCH} & \textbf{9/9} & \textbf{6/6} & \textbf{5/5} & \textbf{5/5} & \textbf{4/5} & \textbf{5/5} & \textbf{95\%} & \textbf{19/20} \\
ACT      & 0/9 & 0/6 & 0/5 & 0/5 & 0/5 & 0/5 & 0\%  & 0/20 \\
w/o F/T  & --  & --  & 1/5 & 1/5 & 0/5 & 1/5 & 15\% & 0/20 \\
w/o MoE  & 9/9 & 6/6 & 5/5 & 5/5 & 5/5 & 2/5 & 85\% & 17/20 \\
\bottomrule[0.85pt]
\end{tabular*}
\end{table}

LATCH failed only once across the approach and insertion tests on the physical robot. In C3, a roll correction in the wrong direction took the terminal outside the range of orientations seen in training.

Under Hard conditions in simulation, the tip entered the target cavity in only 70 of 300 trials with ACT, compared with 298 for LATCH. In validation sequences requiring roll correction, LATCH's angular velocity commands were similar in magnitude to the teacher's. ACT commanded near-zero angular and translational velocities. ACT may have had difficulty distinguishing when to rotate in each direction and when to move down, leading to near-zero commands even when roll correction was needed. On the physical robot, both velocities commanded by ACT approached zero just above the target cavity in nearly every trial, preventing insertion. Even at Easy positions in the approach test, ACT stopped partway or came close to the opening without entering it.

In simulation, the \textit{w/o F/T} variant stopped before latching more often than LATCH (78 vs. 16 times). It also straightened the cable more often in response to bending during insertion (40/95 vs. 12/95 trials). Images alone may have made it difficult to tell whether the latch had engaged or why the cable had bent. In the training demonstrations, the teacher usually straightened the cable if it was already bent before entry. If the cable bent under increasing load during insertion, the teacher kept pressing or attempted recovery. We kept the validation images fixed and replaced only the axial force history with one from a low-load condition. LATCH then predicted downward instead of upward motion in 8 of 14 recovery cases. On the physical robot, \textit{w/o F/T} likewise stalled before latching or repeatedly straightened the cable during insertion, succeeding in only 15\% of trials (3/20). These results suggest that axial force helps the policy select actions when visual inputs are similar.

In simulation, \textit{w/o MoE} and LATCH had similar latching success rates. Under Extreme conditions, \textit{w/o MoE} missed the target cavity less often because its initial alignment errors were smaller, and its latching success rate was slightly higher. In C4 on the physical robot, the policies responded differently to initial misalignment. LATCH lifted the terminal, corrected its position, and latched it. The \textit{w/o MoE} variant retracted too little or moved up and down repeatedly without correcting the position error. The MoE may help the policy switch from insertion to recovery when the alignment motions learned in simulation do not transfer directly to the physical robot.

LATCH and \textit{w/o MoE} each detected 100\% of successful latches. The \textit{w/o F/T} variant detected none of its three successful latches. Axial force may thus aid both action selection and latch detection.

With visual distractors around the housing, LATCH succeeded in 9 of 10 trials (Fig.~\ref{fig:real-trials}).

LATCH straightened the cable and resumed insertion with all three gauges despite their different bending stiffnesses. Latching success was 9/10, 10/10, and 8/10 for AWG~20, 22, and 24, respectively. In some AWG~24 trials, the cable bent again during pressing, and the robot alternated between straightening and pressing without engaging the latch.

\subsubsection{Recovery from Insertion Failures}
In simulation, the policy trained without recovery demonstrations matched LATCH's 100\% latching success rate on Easy but achieved only 21.7\% on Hard and 2.3\% on Extreme. With just 5\% of the recovery demonstrations, these rates rose to 55.3\% and 25.0\%, respectively. With all recovery demonstrations, LATCH achieved 88.7\% on Hard and 68.0\% on Extreme. The differences were most pronounced at higher difficulty levels. Since the sample count was held constant, they reflect recovery content rather than data volume.

Without recovery demonstrations, the policy performed a recovery motion in only 3 of 384 simulated trials across R1--R3. With 5\% of the recovery demonstrations, it began to straighten the cable or reinsert a terminal that had slipped out, and latching success rose from 4.4\% to 37.5\%. With all recovery demonstrations, LATCH achieved 89.8\% latching success (Fig.~\ref{fig:recovery}(b)). On the physical robot, the policy trained with 5\% tended to attempt recovery, whereas the policy trained without recovery demonstrations never did. This suggests that enough simulated recovery demonstrations are needed to reliably resume insertion across cable deformations and contact states.

\begin{figure}[!t]
\centering
\includegraphics[width=\columnwidth]{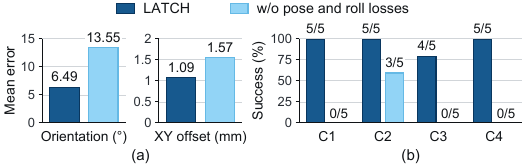}
\caption{Effect of the auxiliary pose losses on (a) mean alignment errors in simulation and (b) real-robot latching (successes/trials).}
\label{fig:pose-ablation}
\end{figure}

\subsubsection{Terminal Alignment}
In simulation, removing the auxiliary pose losses increased the distance from the tip to the target cavity center and roughly doubled the mean orientation error relative to LATCH (Fig.~\ref{fig:pose-ablation}(a)). The gap in latching success rates also widened from Easy to Extreme (Table~\ref{tab:sim-success}).

On the physical robot, the only successes for \textit{w/o pose losses} occurred in C2, twice with a leftward bend and once with a bend in the Side view (Fig.~\ref{fig:pose-ablation}(b)). In failed trials, the terminal appeared to stop above the target cavity, as it did with ACT. The commands showed that the policy repeatedly reversed the directions of horizontal motion and rotation, causing successive corrections to cancel out. An inaccurate terminal orientation estimate may have prevented consistent correction and further insertion.

\section{Conclusion}
\label{sec:conclusion}

We presented LATCH, a sim-to-real visual--force imitation learning framework for inserting a crimped terminal into a connector housing while grasping the flexible cable attached to it. We incorporated measured latching force profiles and sensor characteristics into the simulator. A scripted teacher demonstrated recovery from deliberately induced insertion failures that are difficult to reproduce consistently on a physical robot. A single policy learned both nominal insertion and recovery from these simulated demonstrations.

In the predefined failure-state experiments, recovery demonstrations increased latching success from 4.4\% to 89.8\% in simulation. On the physical robot, LATCH latched in all 15 trials initialized in these failure states, compared with 1 of 15 for the policy trained without them. For visually similar cable bends, the policy generated different actions depending on the axial force history. This suggests that axial force helps the policy decide whether to keep pressing or attempt recovery.

LATCH also latched the terminal in 19 of 20 trials with varying initial cable bends and terminal roll errors and in 9 of 10 trials with visual distractors. These results suggest that a policy trained in simulation without real-world action demonstrations can manipulate a flexible cable to insert and latch a terminal.


\end{document}